\documentclass[conference]{IEEEtran}
\IfFileExists{ot1ptm.fd}{}{}
\IfFileExists{ot1pcr.fd}{}{}
\usepackage{cite}
\usepackage{amsmath,amssymb,amsfonts}
\usepackage{algorithm}
\usepackage{algorithmic}
\usepackage{graphicx}
\usepackage{booktabs}
\usepackage{xcolor}
\usepackage[hidelinks,pdfauthor={Quanrui Feng},pdftitle={Exposure-Gated Logit Standardization for Non-IID Test-Time Adaptation of Vision-Language Models}]{hyperref}

\newtheorem{proposition}{Proposition}
\newtheorem{remark}{Remark}

\newif\ifarxiv
\arxivtrue

\graphicspath{{figures/}}

\title{Exposure-Gated Logit Standardization for Non-IID Test-Time Adaptation of Vision-Language Models}

\author{
\IEEEauthorblockN{Quanrui Feng}
}

\begin{document}
\bstctlcite{IEEEexample:BSTcontrol}
\maketitle

\begin{abstract}
Online logit standardization (LAST) stabilizes test-time adaptation (TTA) by normalizing each class's logits with an exponential moving average (EMA). It works well on supervised classifiers whose logits sit near zero. On vision-language models such as CLIP, however, it breaks down when test streams are non-i.i.d. We trace this failure to two causes. First, CLIP's cosine-similarity logits are large and positive ($\approx 21$--$29$), so LAST's $(0,1)$ initialization leaves a large offset at startup. Second, when one class arrives in a burst, the moving average follows that class upward and suppresses it. Yet the model's own softmax already shows how little background evidence such a batch holds. We propose \textbf{Exposure-Gated Logit Standardization}, which lets this evidence control the update. \textbf{RA-LAST} slows the update of a class when its background exposure is low and shrinks its statistics toward a global reference. \textbf{PI-LAST} also weights the batch moments by background exposure. We test both on four held-out datasets, two CLIP backbones, and five stream regimes. Across four ViT-B/16 benchmarks, PI-LAST improves accuracy over LAST by 7.79 percentage points under class bursts ($\alpha=0.05$) and 16.14 points on long-tail streams. RA-LAST nearly matches the best i.i.d.\ accuracy. Both beat cumulative centering (NEO) after a mid-stream domain switch. Inside three gradient-based TTA methods, RA-LAST averages $51.40\%$ and PI-LAST $50.74\%$, against $43.30\%$ for LAST, $48.73\%$ for a scale-matched LAST, and $47.20\%$ for NEO. Both lead on 100-class CIFAR-100, while simple mean centering leads on 10-class EuroSAT.
\end{abstract}


\section{Introduction}
Vision-language models such as CLIP~\cite{radford2021clip} classify new domains zero-shot, but their accuracy drops sharply under corruptions and distribution shift. Test-time adaptation (TTA) adapts a deployed model online from unlabeled test batches~\cite{wang2021tent,niu2022eata,niu2023sar}. A recent controlled study of CLIP TTA~\cite{huang2026ttabc} shows that unconstrained weight updates can be brittle across shifts. This has drawn interest to light calibration in feature or logit space. Examples are prototype caches~\cite{huang2026pta,zhou2025bca}, cumulative feature centering (NEO)~\cite{murphy2026neo}, logit-origin centering (PLOC)~\cite{sharma2026ploc}, and online per-class logit standardization (LAST)~\cite{last2027}.

\begin{figure}[t]
\centering
\includegraphics[width=\columnwidth]{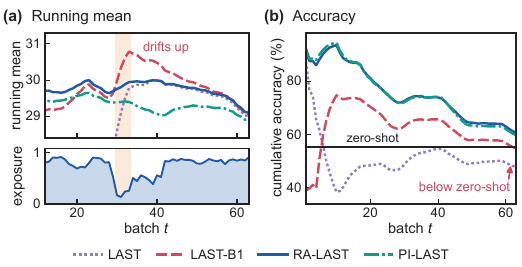}
\caption{\textbf{Standardization can leave CLIP worse off.} A EuroSAT stream with class bursts (ViT-B/16, $\alpha=0.05$). (a) Running mean and background exposure of class $k$ (\emph{Residential}), which fills at least half of each shaded batch. Its exposure falls, yet \texttt{LAST-B1} still takes full steps. From batch 29 to 33 its mean rises by $1.29$, against $0.31$ in RA-LAST and $0.00$ in PI-LAST. Over all ten classes, the range of the mean after batch 5 averages $2.66$, $1.92$, and $1.62$. (b) LAST ($47.9\%$) and \texttt{LAST-B1} ($54.9\%$) end below zero-shot CLIP ($55.4\%$). RA-LAST ($60.8\%$) and PI-LAST ($59.8\%$) end above it.}
\label{fig:mechanism}
\end{figure}

LAST~\cite{last2027} places a normalizer right before the softmax. It tracks the running mean $m_t^k$ and standard deviation $s_t^k$ of each class with an EMA and outputs $\tilde{z}_{t,i}^k = (z_{t,i}^k - m_t^k)/(s_t^k + \epsilon)$. The method was validated on supervised Vision Transformers, whose logits sit near zero. There it helps even when a batch holds almost a single class ($39.5\%\to44.1\%$ on ImageNet-C with ViT-S) or when the data are long-tailed ($56.0\%\to59.4\%$ with ViT-B). Its authors caution, however, that class priors can shift the logit statistics under severe global imbalance. On CLIP, LAST fails under class bursts~\cite{gong2022note,yuan2023rotta} and long-tail label shift for two separate reasons (Fig.~\ref{fig:mechanism}):
\begin{enumerate}
    \item \textbf{Startup offset.} CLIP logits are scaled cosine similarities ($\tau_0 v^\top t_k \approx 21$--$29$). Starting from $(m_0^k, s_0^k)=(0,1)$ leaves a large offset that decays only as $\rho^t$. Dividing by the small early $s_t^k$ then warps the predictions. On our 4-benchmark $\alpha=0.05$ suite, accuracy over the first ten batches (Early-10) falls from $43.25\%$ to $24.33\%$.
    \item \textbf{Moment drift.} Batch-1 initialization (\texttt{LAST-B1}) or a shared batch-1 mean (\texttt{LAST-GlobalInit}) removes the startup offset. The EMA still tracks $\mathbb{E}[z_k]=\sum_j \pi_j \mu_{k|j}$. When class $k$ floods a batch ($\pi_k \uparrow$), $m_t^k$ climbs toward the positive score of class $k$ and pushes the arriving class back down. \texttt{LAST-B1} therefore stays below frozen CLIP on $3/4$ benchmarks at $\alpha=0.05$ ($42.82\%$ vs.\ $43.17\%$ on average).
\end{enumerate}

\begin{figure*}[t]
\centering
\includegraphics[width=\textwidth]{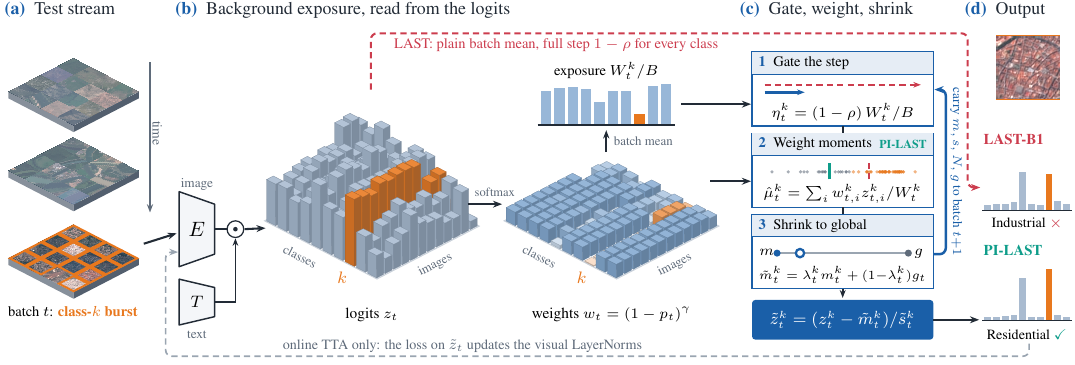}
\caption{\textbf{Overview of RA-LAST and PI-LAST.} Images, bars, and outputs are real values from one burst batch of the stream in Fig.~\ref{fig:mechanism} (batch 33, where \emph{Residential} is class $k$ and fills $72\%$ of the batch). (a) Images of class $k$ (orange frames) flood the stream. (b) CLIP's image and text encoders $E$ and $T$ give the logits $z_t$, and column $k$ forms a ridge (12 of 64 images shown). Its weights collapse, so its exposure $W_t^k/B$ drops to $0.26$, against $0.54$--$0.98$ for the other classes. (c) We \textbf{1}~gate the EMA step by this exposure, \textbf{2}~weight the batch moments, and \textbf{3}~shrink toward a global reference. Step 2 moves the update target of class $k$ from $32.4$ (red) to $28.8$ (green). RA-LAST uses steps 1 and 3, and PI-LAST uses all three. (d) Softmax outputs for one image of class $k$. \texttt{LAST-B1} picks \emph{Industrial}, while PI-LAST keeps \emph{Residential}. Dashed lines show the path of LAST (red) and the gradient path in online TTA (gray).}
\label{fig:overview}
\end{figure*}

Existing alternatives leave gaps. NEO averages all past batches equally. This avoids EMA noise on long static streams, but NEO adapts slowly at startup and stalls when the domain switches or when gradient updates move the encoder. Mean-only centering skips the division by scale. It works well with few classes but loses per-class variance normalization when many classes compete.

We keep the per-class structure of LAST and change only how each class updates its statistics. During a burst of class $k$, most samples in the batch look like class $k$ rather than background. A full-speed update on these samples is what shifts the baseline of class $k$. We therefore measure its \emph{background exposure} from the softmax with weights $w_{t,i}^k = (1-p_{t,i}^k)^\gamma$. We slow the update when exposure is low and pull under-exposed classes toward a shared global estimate (Fig.~\ref{fig:overview}). Two variants separate \emph{how fast} a class updates from \emph{how} its batch moments are computed. \textbf{RA-LAST} combines the exposure-gated rate with global shrinkage and keeps unweighted moments. \textbf{PI-LAST} adds background-weighted moments. Our contributions are:
\begin{enumerate}
    \item \textbf{Failure diagnosis on CLIP.} We separate the startup offset from moment drift with two controlled initializations, \texttt{LAST-B1} and \texttt{LAST-GlobalInit}.
    \item \textbf{Exposure-gated standardization.} We propose RA-LAST and PI-LAST. We show how class bursts reduce the expected nominal step size and how weighting reduces the positive-class share (Proposition~\ref{prop:sensitivity}). Remark~\ref{rem:caveat} states why strict prior invariance does not hold.
    \item \textbf{Controlled study.} We compare both variants with NEO, mean centering, and matched-scale controls across four datasets, two backbones, five stream regimes, and three online TTA methods. We show where each one works best.
\end{enumerate}

\section{Related Work}
\textbf{Online and non-i.i.d.\ TTA.} TENT~\cite{wang2021tent}, EATA~\cite{niu2022eata}, and SAR~\cite{niu2023sar} update normalization parameters online by entropy minimization, but they can destabilize under temporal class correlation. NOTE~\cite{gong2022note} and RoTTA~\cite{yuan2023rotta} reduce this correlation with class-balanced memory banks. LAME~\cite{boudiaf2022lame} refines predictions with Laplacian smoothing and leaves the weights fixed. For VLMs, GRAFT~\cite{rahman2026graft} and RoAR~\cite{kim2026roar} also report drops below zero-shot under correlated streams or skewed class priors. Both adapt class prototypes. In contrast, we repair the logit normalizer itself.

\textbf{CLIP TTA and calibration.} TTA for CLIP covers prompt or encoder adaptation (TPT~\cite{shu2022tpt}, BATCLIP~\cite{maharana2025batclip}, CLIPTTA~\cite{lafon2025cliptta}), training-free cache or prototype updates (TDA~\cite{karmanov2024tda}, StatA~\cite{zanella2025stata}, BCA~\cite{zhou2025bca}, PTA~\cite{huang2026pta}, D$^2$O~\cite{luo2026d2o}), and controlled benchmarks (TTABC~\cite{huang2026ttabc}). NEO~\cite{murphy2026neo} re-centers features with a cumulative mean, PLOC~\cite{sharma2026ploc} centers singleton logits using past samples, and AQR~\cite{mehrbod2025aqr} recalibrates quantiles. DLAE~\cite{wu2026dlae} adjusts logits using predicted class frequencies and deviations from historical confidence. LAST~\cite{last2027} standardizes logits with a fixed-rate EMA per class. We use background exposure to control how each class updates its mean and scale.

\section{Mechanism and Method}

\subsection{Why LAST Breaks on CLIP and How NEO Differs}
Given batch logits $z_t \in \mathbb{R}^{B\times K}$, LAST~\cite{last2027} computes the batch mean $\mu_t^k = \frac{1}{B}\sum_i z_{t,i}^k$ and the unbiased standard deviation $\sigma_t^k = \sqrt{\frac{1}{B-1}\sum_i (z_{t,i}^k - \mu_t^k)^2}$. It updates its running states from $(m_0^k, s_0^k)=(0,1)$ with $\rho=0.9$:
\begin{equation}
m_t^k = \rho m_{t-1}^k + (1-\rho)\mu_t^k, \qquad s_t^k = \rho s_{t-1}^k + (1-\rho)\sigma_t^k,
\end{equation}
and outputs $\tilde{z}_{t,i}^k = (z_{t,i}^k - m_t^k)/(s_t^k + \epsilon)$. On CLIP, $z_{t,i}^k = \tau_0 v_{t,i}^\top t_k$ with $\tau_0=100$ is large and positive ($\bar{z} \approx 21$--$29$). Starting $m_0^k$ at zero therefore leaves an offset of about $\rho^t \bar{z}$. Its size varies across classes once it is divided by the small early values of $s_t^k$.

\begin{remark}[Feature vs.\ Logit Centering on Frozen CLIP]
\label{rem:neo}
With a fixed text matrix $T_0 \in \mathbb{R}^{K\times d}$ and any running visual mean $\bar{f}_t$, the re-centered logits $\tau_0 \frac{v_{t,i}-\bar{f}_t}{\|v_{t,i}-\bar{f}_t\|_2}T_0^\top$ and the centered logits $z_{t,i} - \tau_0\bar{f}_t T_0^\top$ have the same top-1 argmax. NEO~\cite{murphy2026neo} uses the \emph{cumulative} feature mean $\bar{f}_t^{\mathrm{cum}} = \frac{1}{N_t}\sum_{\tau\le t}\sum_i v_{\tau,i}$, whereas EMA centering ($\rho=0.9$, batch-1 init) matches \texttt{Mean-Only (B1, EMA)}. Under continual domain shift or gradient TTA, the cumulative mean keeps old history while the EMA follows the moving distribution.
\end{remark}

\subsection{Exposure-Gated Logit Standardization}
For sample $i$ and class $k$, we define a \emph{background exposure weight} from the unstandardized softmax:
\begin{equation}
p_{t,i} = \mathrm{softmax}(z_{t,i}), \qquad w_{t,i}^k = (1 - p_{t,i}^k)^\gamma,
\label{eq:weights}
\end{equation}
with $\gamma=4$ in all experiments. Let $W_t^k = \sum_{i=1}^B w_{t,i}^k$ be the effective background count of class $k$ in the batch. When class $k$ dominates a batch ($\pi_k \to 1$), confident class-$k$ samples carry tiny weights and $W_t^k/B$ falls. We use this signal in three steps (Fig.~\ref{fig:overview}\ifarxiv, pseudocode in Algorithm~\ref{alg:pilast}\fi):

\begin{enumerate}
    \item \emph{Gate the step.} Class $k$ updates at rate
    \begin{equation}
    \eta_t^k = (1-\rho)\,\mathrm{clip}(W_t^k / B,\, 0,\, 1),
    \label{eq:rate}
    \end{equation}
    and skips the update when $W_t^k < 2$. A shared global reference $(g_t^\mu, g_t^\sigma)$ updates in every batch at rate $1-\rho$. Each class also accumulates its exposure mass $N_t^k = N_{t-1}^k + W_t^k\mathbb{I}[W_t^k \ge 2]$.
    \item \emph{Weight the moments.} \textbf{RA-LAST} keeps the unweighted batch moments $(\mu_t^k, \sigma_t^k)$ and global $(\bar{\mu}_t, \bar{\sigma}_t)$, which isolates gating and shrinkage. \textbf{PI-LAST} weights the moments by background exposure:
    \begin{equation}
    \hat{\mu}_t^k = \frac{\sum_i w_{t,i}^k z_{t,i}^k}{W_t^k}, \quad
    \hat{\sigma}_t^k = \sqrt{\frac{\sum_i w_{t,i}^k (z_{t,i}^k - \hat{\mu}_t^k)^2}{W_t^k - \sum_i (w_{t,i}^k)^2 / W_t^k}},
    \label{eq:weighted}
    \end{equation}
    with analogous weighted global $(g_t^\mu, g_t^\sigma)$. On batch~1, each class starts from its batch moments, or from $(g_1^\mu, g_1^\sigma)$ if $W_1^k < 2$, rather than from $(0,1)$.
    \item \emph{Shrink to the global reference.} With fixed $\kappa=64$, shrinkage blends class and global statistics:
    \begin{equation}
    \begin{gathered}
    \lambda_t^k = \frac{N_t^k}{N_t^k + \kappa}, \\
    \tilde{m}_t^k = \lambda_t^k m_t^k + (1-\lambda_t^k)g_t^\mu, \;
    \tilde{s}_t^k = \lambda_t^k s_t^k + (1-\lambda_t^k)g_t^\sigma.
    \end{gathered}
    \label{eq:shrink}
    \end{equation}
\end{enumerate}

The output is $\tilde{z}_{t,i}^k = \alpha_{\mathrm{ref}}(z_{t,i}^k - \tilde{m}_t^k)/(\tilde{s}_t^k + \epsilon)$. We set $\alpha_{\mathrm{ref}}=1$ for frozen inference and $\alpha_{\mathrm{ref}}=\mathrm{clip}(\mathrm{std}(z_1), 1, 6)$ inside gradient TTA, where Section~\ref{sec:online} controls for this scale. The operator runs in $O(BK)$ time and has no trainable parameters.

\begin{table*}[t]
\centering
\caption{Frozen CLIP ViT-B/16 on four held-out 4,000-sample benchmarks (30 paired orders, $B=64$). We report top-1 accuracy (\%) on IID, $\alpha=0.05$, and long-tail (LT) streams, with 4-benchmark macro recall (MRec) and minority recall (MinR) on LT. Best per column is \textbf{bold} and second-best is \underline{underlined}.}
\label{tab:main}
\setlength{\tabcolsep}{3.5pt}
\renewcommand{\arraystretch}{1.02}
\scriptsize
\begin{tabular}{l|cccc|cccc|cccc|cc}
\toprule
 & \multicolumn{4}{c|}{\textbf{IID Stream (Acc \%)}} & \multicolumn{4}{c|}{\textbf{Non-IID $\alpha=0.05$ (Acc \%)}} & \multicolumn{4}{c|}{\textbf{Global Long-Tail (Acc \%)}} & \multicolumn{2}{c}{\textbf{LT 4-Avg}} \\
\textbf{Method} & C100-G & C100-C & Euro & C10-G & C100-G & C100-C & Euro & C10-G & C100-G & C100-C & Euro & C10-G & MRec & MinR \\
\midrule
Source (CLIP) & 28.25 & 39.97 & 55.40 & 49.05 & 28.25 & 39.97 & 55.40 & 49.05 & 27.92 & 39.21 & 56.19 & 48.95 & 43.27 & 43.17 \\
NEO (Cum.)~\cite{murphy2026neo} & 31.24 & 41.52 & 61.12 & 57.99 & \underline{30.99} & \underline{41.14} & 58.15 & \textbf{54.90} & 30.43 & 40.74 & 54.50 & 51.71 & \textbf{47.38} & 50.42 \\
LAST (Official)~\cite{last2027} & 29.40 & 40.51 & 59.13 & 56.06 & 26.66 & 36.86 & 49.39 & 41.78 & 19.91 & 31.67 & 35.75 & 31.12 & 37.37 & 44.29 \\
LAST (B1-Init) & \underline{32.01} & 42.11 & 60.50 & \textbf{58.16} & 29.73 & 39.57 & 53.74 & 48.23 & 29.56 & 39.50 & 50.71 & 46.27 & 46.40 & \underline{50.90} \\
Mean-Only (0-Init) & 31.27 & 41.74 & \textbf{61.59} & 57.31 & 30.79 & \underline{41.14} & 57.71 & 51.84 & 30.11 & \underline{40.83} & \textbf{58.31} & \underline{52.46} & 47.11 & 48.70 \\
Mean-Only (B1, EMA) & 31.25 & 41.48 & 61.11 & 57.95 & 30.74 & 40.86 & 55.94 & 51.66 & \underline{30.44} & 40.79 & 54.35 & 51.57 & \underline{47.31} & 50.32 \\
Shrink-LAST & \textbf{32.10} & \underline{42.39} & \underline{61.22} & \underline{58.07} & 30.05 & 40.02 & 55.18 & 48.97 & 30.10 & 40.50 & 53.88 & 47.76 & 47.28 & \textbf{50.92} \\
\midrule
\textbf{RA-LAST (Ours)} & \textbf{32.10} & \textbf{42.40} & \underline{61.22} & 57.95 & 30.25 & 40.25 & \underline{58.70} & 52.47 & 30.08 & 40.56 & 54.58 & 47.92 & 47.26 & 50.69 \\
\textbf{PI-LAST (Ours)} & 31.88 & 41.82 & 58.43 & 53.73 & \textbf{31.42} & \textbf{41.48} & \textbf{59.23} & \underline{53.75} & \textbf{30.77} & \textbf{41.16} & \underline{57.98} & \textbf{53.11} & 46.14 & 46.72 \\
\bottomrule
\end{tabular}
\end{table*}

\subsection{Mixture-Moment Analysis and Where Weighting Can Lose}
Does background weighting make $\mu_k^{\mathrm{bg}}$ invariant to the class prior $\pi=(\pi_1,\dots,\pi_K)$? In general, no. Let $a_j=\mathbb{E}[w^k \mid Y=j]$, $b_j=\mathbb{E}[w^k z^k \mid Y=j]$, and $\mu_{k|j}=\mathbb{E}[z^k \mid Y=j]$. The population background-weighted mean is $\mu_k^{\mathrm{bg}}(\pi) = (\sum_j \pi_j b_j)/(\sum_j \pi_j a_j)$. It still depends on $\pi$ whenever negative classes $j\neq k$ differ in their mean logit for class $k$. However, gating and weighting do shrink the two terms that a class-$k$ burst drives:

\begin{proposition}[Step-Size Throttling and Positive-Class Weight Attenuation]
\label{prop:sensitivity}
Suppose batch $t$ has class-$k$ proportion $\pi_k \in (0,1)$ and remaining mass $1-\pi_k$ follows a fixed negative mixture with $\bar{\mu}_{k|-k}<\mu_{k|k}$, $\mu_{k|k}^{\mathrm{bg}}=b_k/a_k$, $\bar{\mu}_{k|-k}^{\mathrm{bg}}=\bar{b}_{-k}/\bar{a}_{-k}$, and $\bar{a}_{-k}>a_k>0$. Let $\Delta_k=\mu_{k|k}-\bar{\mu}_{k|-k}>0$. Then:
\begin{enumerate}
    \item \textbf{Unconditional LAST} updates at fixed rate $1-\rho$ toward $\bar{\mu}_{k|-k}+\pi_k\Delta_k$, giving $\frac{\partial}{\partial \pi_k}\mathbb{E}[m_t^k-m_{t-1}^k]=(1-\rho)\Delta_k$.
    \item For \textbf{RA-LAST}, the nominal rate before skipping updates has expectation $\mathbb{E}[\eta_t^k]=(1-\rho)[\pi_k a_k+(1-\pi_k)\bar{a}_{-k}]$. It decreases strictly to $(1-\rho)a_k$ as $\pi_k\to1$. After initialization, the applied rate is $\eta_t^k\mathbb{I}[W_t^k\ge2]$, whose expectation is at most this nominal expectation.
    \item \textbf{PI-LAST} decomposes as $\mu_k^{\mathrm{bg}}(\pi)=\tilde{\pi}_k\mu_{k|k}^{\mathrm{bg}}+(1-\tilde{\pi}_k)\bar{\mu}_{k|-k}^{\mathrm{bg}}$, with effective positive-class mixing weight
    \begin{equation}
    \tilde{\pi}_k = \frac{\pi_k a_k}{\pi_k a_k + (1-\pi_k)\bar{a}_{-k}} < \pi_k \quad \forall \pi_k \in (0,1).
    \end{equation}
\end{enumerate}
\end{proposition}
\begin{IEEEproof}
Part (1) follows from $\mathbb{E}[\mu_t^k]=\pi_k\mu_{k|k}+(1-\pi_k)\bar{\mu}_{k|-k}$. For Part (2), $\frac{\partial}{\partial \pi_k}\mathbb{E}[W_t^k/B]=a_k-\bar{a}_{-k}<0$, and skipping can only lower the nonnegative rate. For Part (3), $\mu_k^{\mathrm{bg}}(\pi)=\frac{\pi_k a_k \mu_{k|k}^{\mathrm{bg}}+(1-\pi_k)\bar{a}_{-k}\bar{\mu}_{k|-k}^{\mathrm{bg}}}{\pi_k a_k+(1-\pi_k)\bar{a}_{-k}}$; since $a_k<\bar{a}_{-k}$, $\pi_k a_k+(1-\pi_k)\bar{a}_{-k}>a_k$, hence $\tilde{\pi}_k<\pi_k$.
\end{IEEEproof}

\begin{remark}[Boundary of Weighting Claims]
\label{rem:caveat}
Because $w^k=(1-p^k)^\gamma$ correlates with $z^k$ within each class, $\mu_{k|j}^{\mathrm{bg}}\neq\mu_{k|j}$ in general. A lower $\tilde{\pi}_k<\pi_k$ reduces the weight of the positive class, but it does not guarantee less drift than RA-LAST under every distribution. On balanced streams with few classes, down-weighting ambiguous negatives can also add a mild bias. We therefore keep RA-LAST alongside PI-LAST.
\end{remark}

\section{Experiments}

\subsection{Experimental Setup}
\textbf{Datasets and backbones.} We test CLIP ViT-B/16 and ViT-B/32~\cite{radford2021clip} on six held-out benchmarks of 4,000 samples each. They come from four datasets and share no image with our development slices: CIFAR-100 (Gaussian sev.\ 3, Contrast sev.\ 5, indices $2000$--$5999$, $K=100$)~\cite{krizhevsky2009cifar}, EuroSAT ($K=10$)~\cite{helber2019eurosat}, CIFAR-10 (Gaussian sev.\ 3, $K=10$), and SVHN (Clean and Gaussian sev.\ 3, $K=10$)~\cite{netzer2011svhn}. We generate the corruptions ourselves instead of using the released CIFAR-C files. Gaussian noise has $\sigma=0.08$ on $[0,1]$ pixels, and contrast is scaled to $0.18$ around the per-channel image mean.

\begin{table}[t]
\centering
\caption{Ablation on frozen CLIP ViT-B/16 (4-benchmark average accuracy, \%). Early10 covers the first ten batches and Late the rest. $^*$Post-hoc diagnostic with $m_0^k=\bar{z}_1$, $s_0^k=1$.}
\label{tab:ablation}
\setlength{\tabcolsep}{2.6pt}
\renewcommand{\arraystretch}{1.02}
\scriptsize
\begin{tabular}{l|c|c|ccc|c}
\toprule
 & \textbf{IID} & \textbf{$\alpha=0.2$} & \multicolumn{3}{c|}{\textbf{Non-IID ($\alpha=0.05$)}} & \textbf{LT} \\
\textbf{Variant} & Acc & Acc & Acc & Early10 & Late & Acc \\
\midrule
Source & 43.17 & 43.17 & 43.17 & 43.25 & 43.15 & 43.07 \\
LAST (Official) & 46.28 & 42.01 & 38.67 & 24.33 & 41.41 & 29.61 \\
LAST (GlobalInit)$^*$ & 48.16 & 45.83 & 43.54 & 41.74 & 43.88 & 43.61 \\
LAST (B1-Init) & 48.19 & 45.45 & 42.82 & 37.33 & 43.86 & 41.51 \\
NEO (Cum.) & 47.97 & \textbf{47.21} & \underline{46.29} & 39.93 & \textbf{47.51} & 44.35 \\
Mean-Only (B1, EMA) & 47.95 & 46.54 & 44.80 & 40.74 & 45.57 & 44.29 \\
Mean-Only (0) & 47.98 & \underline{46.78} & 45.37 & \underline{43.73} & 45.68 & \underline{45.43} \\
Shrink-LAST & \textbf{48.44} & 45.94 & 43.56 & 40.41 & 44.16 & 43.06 \\
\midrule
\textbf{RA-LAST} & \underline{48.42} & 46.71 & 45.42 & 42.65 & 45.94 & 43.29 \\
\textbf{PI-LAST} & 46.47 & 46.45 & \textbf{46.47} & \textbf{45.52} & \underline{46.65} & \textbf{45.75} \\
\bottomrule
\end{tabular}
\end{table}

\textbf{Streams.} We use 30 paired random orders with $B=64$ and five stream regimes: (i) \textbf{IID}, (ii) \textbf{moderate non-IID} ($\alpha=0.2$), (iii) \textbf{severe non-IID} ($\alpha=0.05$) with 20-slot Dirichlet bursts, (iv) \textbf{long-tail}, and (v) \textbf{domain switch} (CIFAR-100 Gauss $\leftrightarrow$ Contrast, $N=8{,}000$). The long-tail stream uses exponential decay with nominal $\text{IR}=50$ and a random class order per seed. Its effective max-to-min ratios are $27{:}1$ on CIFAR-100 ($N=687$), $47.8{:}1$ on EuroSAT ($N=804$), and $48.5{:}1$ on CIFAR-10 ($N=1{,}087$).

\textbf{Baselines.} We compare with \texttt{Source}, \texttt{NEO (Cum.)}~\cite{murphy2026neo}, and \texttt{LAST (Official)}~\cite{last2027}. \texttt{LAST (B1-Init)}, or \texttt{LAST-B1} in the text, starts from the batch-1 moments. \texttt{Mean-Only} subtracts an EMA mean ($\rho=0.9$) without dividing by scale, starting from zero (0) or from batch~1 (B1). It is an EMA counterpart of PLOC~\cite{sharma2026ploc}, which uses a cumulative mean of past logits. \texttt{Shrink-LAST} adds the shrinkage of Eq.~(\ref{eq:shrink}) to \texttt{LAST-B1} without any exposure terms ($N_t^k=tB$, fixed rate $1-\rho$). We also report a post-hoc diagnostic, \texttt{LAST (GlobalInit)$^*$} ($m_0^k=\bar{z}_1$, $s_0^k=1$). \texttt{LAST (Official)} is our implementation of~\cite{last2027}. Its initialization, update order, unbiased deviation, and constants match the authors' public code.\ifarxiv{} Appendix~\ref{app:setup} gives further details.\fi

\begin{table*}[t]
\centering
\caption{Generalization to SVHN (ViT-B/16) and to CLIP ViT-B/32 (4-benchmark average) over 30 paired orders (accuracy, \%). E10 covers the first ten batches. Best per column is \textbf{bold} and second-best is \underline{underlined}.}
\label{tab:gen}
\setlength{\tabcolsep}{4.0pt}
\renewcommand{\arraystretch}{1.01}
\scriptsize
\begin{tabular}{l|ccc|ccc|cccc}
\toprule
 & \multicolumn{3}{c|}{\textbf{SVHN-Clean-4k (ViT-B/16)}} & \multicolumn{3}{c|}{\textbf{SVHN-Gauss-4k (ViT-B/16)}} & \multicolumn{4}{c}{\textbf{CLIP ViT-B/32 (4-Bench. Avg.)}} \\
\textbf{Method} & IID & $\alpha=0.05$ & LT & IID & $\alpha=0.05$ & LT & IID & $\alpha=0.05$ & E10 ($\alpha=0.05$) & LT \\
\midrule
Source (CLIP) & 40.72 & 40.72 & 40.18 & 17.12 & 17.12 & 19.36 & 37.34 & 37.34 & 37.74 & 36.88 \\
NEO (Cum.)~\cite{murphy2026neo} & \textbf{50.68} & \textbf{45.57} & 42.03 & \textbf{30.94} & \underline{27.45} & \underline{24.84} & 43.66 & \textbf{42.03} & 36.36 & \underline{40.27} \\
LAST (Official)~\cite{last2027} & 49.01 & 38.27 & 29.15 & 29.42 & 19.59 & 13.41 & 41.62 & 34.72 & 20.52 & 26.08 \\
LAST (GlobalInit)$^*$ & 49.26 & 41.58 & 42.51 & 29.53 & 24.19 & 22.84 & 43.32 & 39.12 & 37.32 & 38.01 \\
LAST (B1-Init) & 49.76 & 40.16 & 39.46 & \underline{30.81} & 24.95 & 24.04 & 43.66 & 38.60 & 33.47 & 36.90 \\
Mean-Only (0-Init) & \underline{49.92} & 43.02 & \underline{43.69} & 29.66 & 24.04 & 23.78 & 43.40 & 40.98 & \underline{39.51} & 40.25 \\
Shrink-LAST & 49.90 & 41.32 & 41.81 & \underline{30.81} & 25.28 & 24.82 & \textbf{43.76} & 39.25 & 36.40 & 38.13 \\
\midrule
\textbf{RA-LAST (Ours)} & 49.65 & 44.54 & 42.17 & 30.13 & 25.90 & 23.73 & \underline{43.72} & 40.80 & 38.14 & 38.40 \\
\textbf{PI-LAST (Ours)} & 45.64 & \underline{44.74} & \textbf{44.50} & 27.77 & \textbf{27.51} & \textbf{25.39} & 42.47 & \underline{41.81} & \textbf{40.99} & \textbf{40.60} \\
\bottomrule
\end{tabular}
\end{table*}

\begin{table*}[t]
\centering
\caption{Online gradient TTA with ViT-B/16 on 2,000-sample streams (3-seed mean accuracy, \%). I is IID and $\alpha$ is $\alpha=0.05$. Population standard deviations stay within $1.9$ on CIFAR-100 and $3.4$ on EuroSAT. \texttt{B1-Scaled} and \texttt{Shrink (Sc.)} use the $\alpha_{\mathrm{ref}}$ of RA/PI-LAST. Best is \textbf{bold} and second-best is \underline{underlined}.}
\label{tab:online}
\setlength{\tabcolsep}{3.6pt}
\renewcommand{\arraystretch}{1.02}
\scriptsize
\begin{tabular}{l|cccc|c|cccc|c|cccc|c}
\toprule
 & \multicolumn{5}{c|}{\textbf{TENT}~\cite{wang2021tent}} & \multicolumn{5}{c|}{\textbf{SAR}~\cite{niu2023sar}} & \multicolumn{5}{c}{\textbf{BATCLIP-style}~\cite{maharana2025batclip}} \\
\textbf{Operator} & C100-I & C100-$\alpha$ & Euro-I & Euro-$\alpha$ & Avg. & C100-I & C100-$\alpha$ & Euro-I & Euro-$\alpha$ & Avg. & C100-I & C100-$\alpha$ & Euro-I & Euro-$\alpha$ & Avg. \\
\midrule
Base (None) & 32.15 & 31.67 & 69.85 & 65.10 & 49.69 & 28.52 & 28.20 & 58.62 & 56.40 & 42.93 & 32.30 & 31.87 & 69.72 & 65.70 & 49.90 \\
LAST (Official) & 26.42 & 25.27 & 69.40 & 57.22 & 44.58 & 28.02 & 24.62 & 58.82 & 49.55 & 40.25 & 27.08 & 26.20 & 69.22 & 57.77 & 45.07 \\
LAST (B1-Init) & 37.87 & 35.92 & 69.08 & 63.12 & 51.50 & 31.10 & 30.25 & 59.67 & 57.15 & 44.54 & 38.18 & 36.10 & 69.80 & 63.80 & 51.97 \\
LAST (B1-Scaled) & 38.18 & 36.07 & 66.03 & 60.17 & 50.11 & 32.18 & 31.03 & 60.37 & 58.38 & 45.49 & 38.42 & 35.92 & 67.08 & 60.98 & 50.60 \\
Shrink (Sc.) & \underline{38.33} & 36.38 & \underline{70.27} & 67.40 & 53.10 & 32.23 & 30.87 & 61.45 & 60.50 & 46.26 & \textbf{38.57} & 36.43 & \underline{70.95} & 67.47 & 53.35 \\
NEO (Cum.) & 35.02 & 35.58 & 59.10 & 56.35 & 46.51 & \textbf{34.48} & \textbf{34.70} & 60.87 & 58.05 & \underline{47.02} & 35.80 & 35.75 & 62.90 & 57.82 & 48.07 \\
Mean-Only (0) & 37.42 & 36.15 & \textbf{72.02} & \textbf{69.80} & \textbf{53.85} & 32.20 & 31.42 & \textbf{65.60} & \textbf{63.60} & \textbf{48.20} & 37.45 & 36.15 & \textbf{72.50} & \textbf{70.13} & \textbf{54.06} \\
\midrule
\textbf{RA-LAST (Ours)} & \textbf{38.45} & \underline{36.47} & 70.18 & \underline{69.00} & \underline{53.52} & \underline{32.82} & 30.82 & \underline{61.57} & 61.98 & 46.80 & \underline{38.47} & \underline{36.60} & 70.92 & \underline{69.48} & \underline{53.87} \\
\textbf{PI-LAST (Ours)} & 37.67 & \textbf{37.23} & 66.72 & 68.32 & 52.48 & 31.55 & \underline{31.90} & 61.37 & \underline{63.20} & 47.00 & 37.78 & \textbf{36.97} & 67.47 & 68.73 & 52.74 \\
\bottomrule
\end{tabular}
\end{table*}

\subsection{Frozen-CLIP Streams and Component Ablation}
\textbf{Startup offset and moment drift.} We first test each operator on frozen CLIP (Tables~\ref{tab:main} and~\ref{tab:ablation}). LAST falls 4.50 percentage points below the source model at $\alpha=0.05$ ($38.67\%$ vs.\ $43.17\%$) and drops to $29.61\%$ on long-tail streams. Fixing only the shared batch-1 offset (\texttt{LAST-GlobalInit}$^*$) lifts Early-10 accuracy from $24.33\%$ to $41.74\%$. The startup offset thus explains a large share of the early drop, but not all of it. \texttt{LAST-B1} still trails frozen CLIP on $3/4$ burst benchmarks ($42.82\%$ on average) and on long-tail streams ($41.51\%$). At $\alpha=0.05$, PI-LAST gains 3.65 percentage points over \texttt{LAST-B1} ($120/120$ paired orders), 2.93 over \texttt{LAST-GlobalInit}$^*$, and 7.79 over LAST. On long-tail streams, it gains 4.24 points over \texttt{LAST-B1} and 16.14 over LAST.

\textbf{Comparison with NEO and mean centering.} On static $\alpha=0.05$ streams, NEO catches up in the late batches once enough samples accumulate ($47.51\%$ vs.\ $46.65\%$ for PI-LAST). PI-LAST leads by $+5.59\%$ in Early-10 ($45.52\%$ vs.\ $39.93\%$) and wins $3/4$ benchmarks overall ($79/120$ pairs). It also beats NEO on all four long-tail benchmarks ($45.75\%$ vs.\ $44.35\%$, $76/120$ wins). Its minority recall is lower ($46.72\%$ vs.\ $50.42\%$ for NEO and $50.69\%$ for RA-LAST). Against \texttt{Mean-Only (0)}, PI-LAST leads by $+1.10\%$ at $\alpha=0.05$ ($105/120$ wins) and by a small margin on long-tail streams ($45.75\%$ vs.\ $45.43\%$). LAME~\cite{boudiaf2022lame} is built for non-i.i.d.\ batches. It leads on two burst benchmarks (C100-C $43.14\%$, EuroSAT $62.28\%$) but averages $42.86\%$ at $\alpha=0.05$ and $33.95\%$ on IID. We report its best variant here, the kNN affinity with $k=5$\ifarxiv{} (all three in Appendix~\ref{app:lame})\fi.

\textbf{What each component adds.} Table~\ref{tab:ablation} separates rate gating from weighted moments. RA-LAST keeps unweighted moments and reaches $48.42\%$ on IID, level with Shrink-LAST ($48.44\%$). It loses only $0.21\%$ to \texttt{LAST-B1} on CIFAR-10-G. It also raises accuracy to $45.42\%$ at $\alpha=0.05$ and $46.71\%$ at $\alpha=0.2$. The weighted moments of PI-LAST add $+1.05\%$ under severe bursts and $+2.46\%$ on long-tail streams. In return, they cost $2.79\%$--$4.22\%$ on the two 10-class IID streams (EuroSAT and CIFAR-10-G), the kind of bias Remark~\ref{rem:caveat} warns about.\ifarxiv{} Appendix~\ref{app:split} splits the two factors further.\fi

\subsection{Generalization, Domain Switch, and Sensitivity}
\textbf{Unseen data and a second backbone.} Table~\ref{tab:gen} repeats the test on SVHN and on CLIP ViT-B/32, and the pattern is similar. PI-LAST ranks first on SVHN-Gauss at $\alpha=0.05$ ($27.51\%$, $+7.92\%$ over LAST) and in all three long-tail columns ($44.50\%$, $25.39\%$, and $40.60\%$). On ViT-B/32, it beats NEO by $+4.63\%$ in Early-10 ($40.99\%$ vs.\ $36.36\%$). RA-LAST nearly ties the best ViT-B/32 i.i.d.\ accuracy ($43.72\%$ vs.\ $43.76\%$).

\begin{figure}[t]
\centering
\includegraphics[width=\columnwidth]{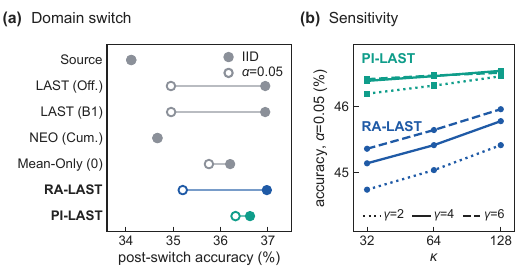}
\caption{Frozen CLIP ViT-B/16, 30 paired orders. (a) Accuracy after a switch between CIFAR-100 Gauss and Contrast, averaged over both directions. The two markers coincide for Source and NEO. (b) 4-benchmark average at $\alpha=0.05$ for nine settings of $\gamma$ and $\kappa$.}
\label{fig:combined}
\end{figure}

\textbf{Domain switch.} We next change the corruption mid-stream (Fig.~\ref{fig:combined}(a)). The cumulative mean of NEO cannot forget the first domain. Its post-switch accuracy is $34.66\%$ on IID and $34.67\%$ at $\alpha=0.05$. On Gauss$\to$Contrast, it even falls below zero-shot CLIP ($39.07\%$ vs.\ $39.97\%$). In contrast, an EMA forgets old history. On IID, LAST already recovers to $36.94\%$, and RA-LAST keeps this gain ($36.98\%$, $+2.32\%$ over NEO). At $\alpha=0.05$, PI-LAST ranks first ($36.32\%$, $+1.65\%$ over NEO and $+1.37\%$ over LAST).

\textbf{Sensitivity.} Fig.~\ref{fig:combined}(b) varies $\gamma$ and $\kappa$ over nine settings. At $\alpha=0.05$, accuracy varies by $0.35\%$ for PI-LAST and by $1.22\%$ for RA-LAST, which gains from larger $\gamma$ and $\kappa$. On IID, it varies by $0.66\%$ and $0.13\%$. Every setting stays above \texttt{LAST-B1} ($42.82\%$) at $\alpha=0.05$.\ifarxiv{} Appendix~\ref{app:sens} lists all settings.\fi

\begin{table}[t]
\centering
\caption{Averages of Table~\ref{tab:online} over the three bases and two streams (accuracy, \%).}
\label{tab:overall}
\setlength{\tabcolsep}{6pt}
\renewcommand{\arraystretch}{1.02}
\scriptsize
\begin{tabular}{l|c|cc}
\toprule
\textbf{Operator} & All 12 cells & CIFAR-100 ($K$=100) & EuroSAT ($K$=10) \\
\midrule
Base (None) & 47.51 & 30.78 & 64.23 \\
LAST (Official) & 43.30 & 26.27 & 60.33 \\
LAST (B1-Init) & 49.34 & 34.90 & 63.77 \\
LAST (B1-Scaled) & 48.73 & 35.30 & 62.17 \\
Shrink (Sc.) & 50.90 & 35.47 & 66.34 \\
NEO (Cum.) & 47.20 & 35.22 & 59.18 \\
Mean-Only (0) & \textbf{52.04} & 35.13 & \textbf{68.94} \\
\midrule
\textbf{RA-LAST (Ours)} & \underline{51.40} & \textbf{35.60} & \underline{67.19} \\
\textbf{PI-LAST (Ours)} & 50.74 & \underline{35.52} & 65.97 \\
\bottomrule
\end{tabular}
\end{table}

\subsection{Online Gradient TTA and Matched-Scale Controls}
\label{sec:online}
We next place the operators inside three gradient-based TTA methods, on held-out 2,000-sample streams of CIFAR-100 (Gauss) and EuroSAT with three seeds. \textbf{TENT}~\cite{wang2021tent} uses AdamW with $\text{lr}=5\times10^{-4}$. \textbf{SAR}~\cite{niu2023sar} uses SAM-SGD with $\text{lr}=10^{-3}$, $\rho=0.05$, and margin $0.4\ln K$. Our \textbf{BATCLIP-style} base takes the entropy, image-text alignment, and inter-class separation losses of BATCLIP~\cite{maharana2025batclip} and updates only the visual LayerNorms (AdamW, $\text{lr}=5\times10^{-4}$). The standardized logits enter the loss with detached statistics, which is the LAST$^\dagger$ setting of~\cite{last2027}. We add two controls. \texttt{LAST (B1-Scaled)} multiplies \texttt{LAST-B1} by the $\alpha_{\mathrm{ref}}$ of RA-LAST and PI-LAST, which tests whether logit scale alone explains the gain. \texttt{Shrink (Sc.)} does the same for Shrink-LAST, so it differs from RA-LAST only in the exposure terms $W_t^k$.

\textbf{Scale and shrinkage do not explain the gain.} Tables~\ref{tab:online} and~\ref{tab:overall} test rescaling first. Adding $\alpha_{\mathrm{ref}}$ to \texttt{LAST-B1} lowers its 12-cell average from $49.34\%$ to $48.73\%$, with a drop of up to $2.95\%$ on EuroSAT at $\alpha=0.05$. A likely reason is that scaling up drifted logits feeds noisier gradients into entropy minimization. RA-LAST ($51.40\%$) and PI-LAST ($50.74\%$) beat \texttt{LAST (B1-Scaled)} by $+2.67\%$ and $+2.01\%$. On EuroSAT at $\alpha=0.05$, RA-LAST leads it by $+8.83\%$ with TENT and $+8.50\%$ with the BATCLIP-style base. With shrinkage matched as well, RA-LAST still gains $+0.88\%$ over \texttt{Shrink (Sc.)} on the six $\alpha=0.05$ cells, and the gain is positive in all three seeds. Nearly all of it comes from EuroSAT ($+1.70\%$, against $+0.07\%$ on CIFAR-100). On IID, the gain is $+0.10\%$. Exposure gating therefore helps mainly under 10-class bursts.

\textbf{Cumulative history hurts gradient adaptation.} Under the AdamW updates of TENT and the BATCLIP-style base, the cumulative mean of NEO lags behind the moving encoder. NEO falls below the base without standardization ($46.51\%$ vs.\ $49.69\%$ on TENT, $48.07\%$ vs.\ $49.90\%$ on BATCLIP-style). Across all 12 cells, it trails RA-LAST by $4.20\%$. NEO leads only with SAR on CIFAR-100 ($34.48\%$ and $34.70\%$), where SGD barely moves the weights.

\textbf{Where mean centering wins.} We split the 12 cells by class count. On 100-class CIFAR-100, RA-LAST ($35.60\%$) and PI-LAST ($35.52\%$) rank first and second, ahead of NEO ($35.22\%$), \texttt{Mean-Only (0)} ($35.13\%$), and every LAST variant. On 10-class EuroSAT, \texttt{Mean-Only (0)} wins ($68.94\%$ vs.\ $67.19\%$ and $65.97\%$), and it also leads the 12-cell average ($52.04\%$ vs.\ $51.40\%$ for RA-LAST). With few classes, dividing by the per-class scale appears to add variance to the entropy gradients.

\section{Conclusion and Limitations}
LAST breaks on non-i.i.d.\ CLIP streams for two separate reasons. Starting at zero collides with CLIP's positive logits, and a full-speed update during a burst pulls the running mean of a class toward itself. Fixing the first batch is therefore not enough. A per-class normalizer must also slow down when a batch carries little background evidence for that class. RA-LAST and PI-LAST do this without trainable parameters. Both improve on LAST under severe bursts and long-tail streams, and RA-LAST keeps its i.i.d.\ accuracy. Inside three online TTA methods, both beat LAST, scale-matched LAST, and NEO on average. They rank first and second on 100-class CIFAR-100.

\textbf{Limitations.} Background weighting lowers the weight of the positive class but does not guarantee prior invariance. PI-LAST loses accuracy on balanced streams with few classes, where RA-LAST or mean centering is safer. NEO stays stronger in the late batches of static streams, and mean centering leads on 10-class EuroSAT under gradient TTA. Future work will switch among these operators online and test ImageNet-C and supervised backbones.

\ifarxiv\section*{Declaration of Generative AI Use}\else\section*{Acknowledgment}\fi
The author used generative AI tools to improve clarity and polish the language of the manuscript. The author then reviewed and revised the text and takes full responsibility for its content.

\bibliographystyle{IEEEtran}
\bibliography{references}

\appendices
\section{Experimental Details}
\label{app:setup}
\begin{table*}[t]
\centering
\caption{Online gradient TTA: mean accuracy $\pm$ population standard deviation over seeds 42, 43, and 44 (\%) for every cell of Table~\ref{tab:online}. I is IID and $\alpha$ is $\alpha=0.05$.}
\label{tab:app_online}
\setlength{\tabcolsep}{1.9pt}
\scriptsize
\begin{tabular}{l|cccc|cccc|cccc}
\toprule
 & \multicolumn{4}{c|}{\textbf{TENT}} & \multicolumn{4}{c|}{\textbf{SAR}} & \multicolumn{4}{c}{\textbf{BATCLIP-style}} \\
\textbf{Operator} & C100-I & C100-$\alpha$ & Euro-I & Euro-$\alpha$ & C100-I & C100-$\alpha$ & Euro-I & Euro-$\alpha$ & C100-I & C100-$\alpha$ & Euro-I & Euro-$\alpha$ \\
\midrule
Base (None) & 32.15{\tiny$\pm$0.66} & 31.67{\tiny$\pm$0.14} & 69.85{\tiny$\pm$0.91} & 65.10{\tiny$\pm$1.94} & 28.52{\tiny$\pm$0.88} & 28.20{\tiny$\pm$1.44} & 58.62{\tiny$\pm$0.52} & 56.40{\tiny$\pm$1.02} & 32.30{\tiny$\pm$0.55} & 31.87{\tiny$\pm$0.31} & 69.72{\tiny$\pm$1.09} & 65.70{\tiny$\pm$1.24} \\
LAST (Off.) & 26.42{\tiny$\pm$1.90} & 25.27{\tiny$\pm$1.18} & 69.40{\tiny$\pm$1.30} & 57.22{\tiny$\pm$2.92} & 28.02{\tiny$\pm$1.41} & 24.62{\tiny$\pm$0.17} & 58.82{\tiny$\pm$0.54} & 49.55{\tiny$\pm$3.36} & 27.08{\tiny$\pm$1.51} & 26.20{\tiny$\pm$0.95} & 69.22{\tiny$\pm$0.92} & 57.77{\tiny$\pm$2.69} \\
LAST (B1) & 37.87{\tiny$\pm$0.73} & 35.92{\tiny$\pm$0.68} & 69.08{\tiny$\pm$1.21} & 63.12{\tiny$\pm$2.09} & 31.10{\tiny$\pm$0.82} & 30.25{\tiny$\pm$0.99} & 59.67{\tiny$\pm$0.33} & 57.15{\tiny$\pm$0.98} & 38.18{\tiny$\pm$0.71} & 36.10{\tiny$\pm$0.73} & 69.80{\tiny$\pm$1.17} & 63.80{\tiny$\pm$2.16} \\
LAST (B1-Sc.) & 38.18{\tiny$\pm$0.31} & 36.07{\tiny$\pm$0.75} & 66.03{\tiny$\pm$1.07} & 60.17{\tiny$\pm$3.03} & 32.18{\tiny$\pm$1.42} & 31.03{\tiny$\pm$0.82} & 60.37{\tiny$\pm$1.18} & 58.38{\tiny$\pm$1.46} & 38.42{\tiny$\pm$0.41} & 35.92{\tiny$\pm$0.70} & 67.08{\tiny$\pm$1.08} & 60.98{\tiny$\pm$2.91} \\
Shrink (Sc.) & 38.33{\tiny$\pm$0.54} & 36.38{\tiny$\pm$0.21} & 70.27{\tiny$\pm$1.35} & 67.40{\tiny$\pm$1.27} & 32.23{\tiny$\pm$0.38} & 30.87{\tiny$\pm$1.00} & 61.45{\tiny$\pm$0.61} & 60.50{\tiny$\pm$2.34} & 38.57{\tiny$\pm$0.67} & 36.43{\tiny$\pm$0.22} & 70.95{\tiny$\pm$1.46} & 67.47{\tiny$\pm$1.39} \\
NEO (Cum.) & 35.02{\tiny$\pm$0.65} & 35.58{\tiny$\pm$0.41} & 59.10{\tiny$\pm$0.19} & 56.35{\tiny$\pm$1.68} & 34.48{\tiny$\pm$0.49} & 34.70{\tiny$\pm$0.39} & 60.87{\tiny$\pm$0.59} & 58.05{\tiny$\pm$0.41} & 35.80{\tiny$\pm$0.58} & 35.75{\tiny$\pm$0.35} & 62.90{\tiny$\pm$1.25} & 57.82{\tiny$\pm$1.69} \\
Mean-Only (0) & 37.42{\tiny$\pm$0.50} & 36.15{\tiny$\pm$0.29} & 72.02{\tiny$\pm$0.86} & 69.80{\tiny$\pm$2.03} & 32.20{\tiny$\pm$0.54} & 31.42{\tiny$\pm$0.57} & 65.60{\tiny$\pm$0.45} & 63.60{\tiny$\pm$2.47} & 37.45{\tiny$\pm$0.63} & 36.15{\tiny$\pm$0.25} & 72.50{\tiny$\pm$0.52} & 70.13{\tiny$\pm$2.09} \\
\textbf{RA-LAST} & 38.45{\tiny$\pm$0.48} & 36.47{\tiny$\pm$0.27} & 70.18{\tiny$\pm$1.55} & 69.00{\tiny$\pm$2.33} & 32.82{\tiny$\pm$0.22} & 30.82{\tiny$\pm$0.47} & 61.57{\tiny$\pm$0.83} & 61.98{\tiny$\pm$2.82} & 38.47{\tiny$\pm$0.80} & 36.60{\tiny$\pm$0.21} & 70.92{\tiny$\pm$1.32} & 69.48{\tiny$\pm$2.22} \\
\textbf{PI-LAST} & 37.67{\tiny$\pm$0.45} & 37.23{\tiny$\pm$0.31} & 66.72{\tiny$\pm$1.22} & 68.32{\tiny$\pm$2.43} & 31.55{\tiny$\pm$0.80} & 31.90{\tiny$\pm$0.32} & 61.37{\tiny$\pm$0.79} & 63.20{\tiny$\pm$1.53} & 37.78{\tiny$\pm$0.57} & 36.97{\tiny$\pm$0.20} & 67.47{\tiny$\pm$1.40} & 68.73{\tiny$\pm$2.24} \\
\bottomrule
\end{tabular}
\end{table*}

\textbf{Data.} CIFAR-100 uses test images $2000$--$5999$ and CIFAR-10 test images $0$--$3999$. EuroSAT uses positions $2000$--$5999$ of a fixed random permutation of the 27{,}000 images, and SVHN the first 4{,}000 positions of a fixed permutation of the test set. Development used only CIFAR-100 test images $0$--$1999$ and the first 2{,}000 EuroSAT positions. Corruptions are applied at native resolution before CLIP preprocessing: Gaussian noise is $\mathrm{clip}(x+\mathcal{N}(0,0.08^2),0,1)$, and contrast is $\mathrm{clip}(0.18(x-\bar{x})+\bar{x},0,1)$ with $\bar{x}$ the per-channel image mean. The noise of each image is fixed, so all methods see identical inputs.

\begin{algorithm}[t]
\caption{Exposure-Gated Logit Standardization (RA-LAST / PI-LAST)}
\label{alg:pilast}
\begin{algorithmic}[1]
\REQUIRE $z_t \in \mathbb{R}^{B \times K}$; $\rho=0.9$, $\gamma=4$, $\kappa=64$, $\epsilon=10^{-5}$.
\STATE $p_{t,i}=\mathrm{softmax}(z_{t,i})$; $w_{t,i}^k=(1-p_{t,i}^k)^\gamma$; $W_t^k=\sum_i w_{t,i}^k$; $v_t^k=\mathbb{I}[W_t^k \ge 2]$.
\STATE Batch moments $(\mu_t^k,\sigma_t^k)$ and global $(b_t^\mu, b_t^\sigma)$: unweighted (\textbf{RA-LAST}) or weighted via Eq.~(\ref{eq:weighted}) (\textbf{PI-LAST}).
\IF{$t=1$}
    \STATE $g_1^\mu \gets b_1^\mu, g_1^\sigma \gets b_1^\sigma$; $m_1^k \gets \mu_1^k$ if $v_1^k$ else $g_1^\mu$ (same for $s_1^k$); $N_1^k \gets W_1^k v_1^k$.
\ELSE
    \STATE Update $g_t^\mu, g_t^\sigma$ at rate $1-\rho$; $\eta_t^k \gets (1-\rho)\,\mathrm{clip}(W_t^k/B,0,1)$.
    \STATE If $v_t^k=1$: $m_t^k \gets (1-\eta_t^k)m_{t-1}^k + \eta_t^k\mu_t^k$, $s_t^k \gets (1-\eta_t^k)s_{t-1}^k + \eta_t^k\sigma_t^k$, $N_t^k \gets N_{t-1}^k + W_t^k$.
\ENDIF
\STATE Shrink via Eq.~(\ref{eq:shrink}); output $\tilde{z}_{t,i}^k = \alpha_{\mathrm{ref}}(z_{t,i}^k-\tilde{m}_t^k)/(\tilde{s}_t^k+\epsilon)$.
\end{algorithmic}
\end{algorithm}
\textbf{Model and prompts.} We use the OpenAI CLIP weights with one prompt per class: ``a photo of a \{class\}.'' for CIFAR, ``a centered satellite photo of \{class\}.'' for EuroSAT, and ``a street view photo of the number \{digit\}.'' for SVHN. For EuroSAT we use descriptive class names (for example, ``Annual Crop Land'').

\textbf{Streams.} For a Dirichlet stream, each class draws proportions over 20 time slots from $\mathrm{Dir}(\alpha)$, its images are split over the slots by a multinomial draw, and images are shuffled within each slot. Batches of 64 are then cut from the concatenated slots. For the long-tail stream, class order is randomized per seed and class sizes decay exponentially with nominal ratio 50. Minority recall averages the rarest $30\%$ of the classes. Every method sees the same 30 orders.

\begin{table}[t]
\centering
\caption{Rate gating versus background weighting on frozen CLIP ViT-B/16 (accuracy, \%, 30 orders). All rows keep the shrinkage of Eq.~(\ref{eq:shrink}).}
\label{tab:app_split}
\setlength{\tabcolsep}{1.9pt}
\scriptsize
\begin{tabular}{l|cccc|cccc}
\toprule
 & \multicolumn{4}{c|}{\textbf{4-benchmark average}} & \multicolumn{4}{c}{\textbf{Each benchmark, $\alpha$=0.05}} \\
\textbf{Moments} & IID & $\alpha$=.2 & $\alpha$=.05 & LT & C100-G & C100-C & Euro & C10-G \\
\midrule
Unweighted & 48.43 & 46.01 & 43.83 & 43.29 & 30.06 & 40.05 & 55.99 & 49.23 \\
\ + gate (RA) & 48.42 & 46.71 & 45.42 & 43.29 & 30.25 & 40.25 & 58.70 & 52.47 \\
Weighted & 46.48 & 46.47 & 46.27 & 45.74 & 31.39 & 41.44 & 58.63 & 53.62 \\
\ + gate (PI) & 46.47 & 46.45 & 46.47 & 45.75 & 31.42 & 41.48 & 59.23 & 53.75 \\
\midrule
PI w/o $\tilde{s}$ & 47.32 & 47.20 & 47.20 & 46.74 & 31.19 & 41.47 & 60.13 & 55.99 \\
\bottomrule
\end{tabular}
\end{table}

\textbf{Online TTA.} The base updates visual LayerNorm parameters only. TENT and BATCLIP-style adaptation use AdamW with weight decay $0.01$. SAR uses momentum $0.9$, leaves the last three transformer blocks and the final LayerNorm fixed, and restores the model when the moving average of its loss falls below $0.2$. Each batch is predicted with the logits computed before its own update. The output scale $\alpha_{\mathrm{ref}}$ is the mean per-sample logit standard deviation of the first batch, clipped to $[1,6]$. Model weights are reset at the start of each stream.

\section{Additional Results}
\label{app:online}\label{app:split}\label{app:sens}\label{app:drift}\label{app:lame}
\textbf{Online TTA with standard deviations.} Table~\ref{tab:app_online} gives every cell with its spread over three seeds. Over the six $\alpha=0.05$ cells, RA-LAST minus \texttt{Shrink (Sc.)} is $+0.84\%$, $+1.31\%$, and $+0.50\%$ for the three seeds. It averages $+1.70\%$ on EuroSAT and $+0.07\%$ on CIFAR-100.

\textbf{Rate gating versus background weighting.} Table~\ref{tab:app_split} toggles the two factors separately. With unweighted moments, gating adds $+1.59\%$ at $\alpha=0.05$ and $+0.70\%$ at $\alpha=0.2$, and changes IID and long-tail accuracy by at most $0.01\%$. Once the moments are weighted, gating adds only $+0.20\%$ at $\alpha=0.05$, likely because weighting already reduces most of the burst. The two mechanisms therefore overlap: RA-LAST relies on the gate and PI-LAST on the weights.

The last row removes the division by $\tilde{s}_t^k$ from PI-LAST. The division helps slightly on CIFAR-100 in seven of the eight stream--corruption pairs but costs accuracy on the two 10-class benchmarks, so the average is higher without it. This matches the class-count split in Section~\ref{sec:online}.

\begin{table}[t]
\centering
\caption{Sensitivity to $\gamma$ and $\kappa$ (4-benchmark average accuracy, \%, ViT-B/16, 30 orders). The paper uses $\gamma=4$, $\kappa=64$.}
\label{tab:app_sens}
\setlength{\tabcolsep}{6pt}
\footnotesize
\begin{tabular}{cc|cc|cc}
\toprule
 & & \multicolumn{2}{c|}{\textbf{RA-LAST}} & \multicolumn{2}{c}{\textbf{PI-LAST}} \\
$\gamma$ & $\kappa$ & IID & $\alpha=0.05$ & IID & $\alpha=0.05$ \\
\midrule
2 & 32 & 48.35 & 44.74 & 46.89 & 46.20 \\
2 & 64 & 48.42 & 45.04 & 46.92 & 46.32 \\
2 & 128 & 48.46 & 45.42 & 46.92 & 46.46 \\
4 & 32 & 48.33 & 45.14 & 46.44 & 46.40 \\
4 & 64 & 48.42 & 45.42 & 46.47 & 46.47 \\
4 & 128 & 48.44 & 45.78 & 46.51 & 46.55 \\
6 & 32 & 48.33 & 45.36 & 46.26 & 46.42 \\
6 & 64 & 48.42 & 45.65 & 46.28 & 46.48 \\
6 & 128 & 48.43 & 45.96 & 46.30 & 46.52 \\
\bottomrule
\end{tabular}
\end{table}

\begin{table}[t]
\centering
\caption{LAME on frozen CLIP ViT-B/16 with each affinity in the official code (accuracy, \%, 30 orders).}
\label{tab:app_lame}
\setlength{\tabcolsep}{4pt}
\footnotesize
\begin{tabular}{ll|cccc|c}
\toprule
\textbf{Affinity} & \textbf{Stream} & C100-G & C100-C & Euro & C10-G & \textbf{Avg.} \\
\midrule
kNN ($k=5$) & IID & 25.39 & 38.83 & 42.63 & 28.93 & 33.95 \\
 & $\alpha=0.05$ & 27.99 & 43.14 & 62.28 & 38.05 & 42.86 \\
 & Long-Tail & 25.29 & 38.90 & 52.74 & 31.86 & 37.20 \\
\midrule
Linear & IID & 1.29 & 2.43 & 12.56 & 9.78 & 6.51 \\
 & $\alpha=0.05$ & 5.95 & 13.02 & 46.75 & 38.63 & 26.09 \\
 & Long-Tail & 1.43 & 3.71 & 26.97 & 14.91 & 11.75 \\
\midrule
RBF & IID & 1.27 & 2.37 & 12.08 & 9.74 & 6.37 \\
 & $\alpha=0.05$ & 4.27 & 12.67 & 46.89 & 33.77 & 24.40 \\
 & Long-Tail & 1.26 & 3.41 & 27.00 & 11.31 & 10.75 \\
\bottomrule
\end{tabular}
\end{table}

\textbf{Confidence intervals.} The order-level win counts in the main text treat the images as fixed. Resampling images instead (4{,}000 bootstrap draws, each image averaged over the 30 orders), PI-LAST minus \texttt{Mean-Only (0)} at $\alpha=0.05$ is $+1.10\%$ ($95\%$ interval $[+0.78,+1.41]$), and PI-LAST minus NEO is $+0.17\%$ ($95\%$ interval $[-0.18,+0.54]$). PI-LAST and NEO are thus close in overall accuracy on this stream. The clearer gap is in the first ten batches (Table~\ref{tab:ablation}).

\textbf{Sensitivity to $\gamma$ and $\kappa$.} Table~\ref{tab:app_sens} lists all nine settings. RA-LAST gains from larger $\gamma$ and $\kappa$ at $\alpha=0.05$. PI-LAST changes less there, and loses some IID accuracy as $\gamma$ grows. We did not retune either value for the reported results.

\newpage
\begin{table}[t]
\centering
\caption{Running-mean drift for every EuroSAT class on the stream of Fig.~\ref{fig:mechanism} ($\alpha=0.05$). \emph{Change}: from 4 batches before the peak of $\pi_k(t)$ to 3 batches after it. \emph{Range}: maximum minus minimum after batch 5.}
\label{tab:app_drift}
\setlength{\tabcolsep}{2.6pt}
\footnotesize
\begin{tabular}{l|cc|ccc|ccc}
\toprule
 & \multicolumn{2}{c|}{\textbf{Peak}} & \multicolumn{3}{c|}{\textbf{Change around peak}} & \multicolumn{3}{c}{\textbf{Range}} \\
\textbf{Class} & $t$ & $\pi_k$ & B1 & RA & PI & B1 & RA & PI \\
\midrule
AnnualCrop & 58 & 0.70 & $-0.29$ & $-0.12$ & $-0.01$ & 3.03 & 1.93 & 1.40 \\
Forest & 61 & 0.98 & $+0.03$ & $-0.02$ & $-0.09$ & 2.43 & 1.89 & 1.86 \\
HerbaceousVeg. & 14 & 0.98 & $+2.11$ & $+0.87$ & $+0.72$ & 2.97 & 2.09 & 2.00 \\
Highway & 53 & 0.77 & $+1.08$ & $+0.46$ & $+0.16$ & 3.18 & 1.93 & 1.59 \\
Industrial & 3 & 0.84 & $-1.85$ & $+1.33$ & $+0.89$ & 3.24 & 2.33 & 1.28 \\
Pasture & 19 & 0.61 & $+1.15$ & $+0.71$ & $+0.55$ & 2.51 & 1.71 & 1.59 \\
PermanentCrop & 44 & 0.83 & $+0.90$ & $+0.44$ & $+0.25$ & 3.01 & 2.06 & 1.65 \\
Residential & 30 & 0.88 & $+1.14$ & $+0.17$ & $-0.11$ & 2.09 & 1.88 & 1.58 \\
River & 28 & 0.94 & $+0.75$ & $+0.51$ & $+0.42$ & 2.30 & 1.88 & 1.67 \\
SeaLake & 7 & 1.00 & $+0.15$ & $-0.72$ & $-0.78$ & 1.81 & 1.46 & 1.58 \\
\midrule
Mean & & & $+0.51$ & $+0.36$ & $+0.20$ & 2.66 & 1.92 & 1.62 \\
\bottomrule
\end{tabular}
\end{table}

\textbf{LAME with each affinity.} LAME depends strongly on its affinity (Table~\ref{tab:app_lame}). The main text reports kNN, the best of the three here. All runs use the functions of the official code on our cached CLIP features and the same 30 orders.

\textbf{Drift of every class.} Fig.~\ref{fig:mechanism}(a) shows one class with a clear burst. Table~\ref{tab:app_drift} gives all ten. The size of the effect differs by class, and \emph{Industrial} and \emph{SeaLake} peak within the first seven batches, while the means are still settling. On average the range falls from $2.66$ in \texttt{LAST-B1} to $1.92$ in RA-LAST and $1.62$ in PI-LAST. On CIFAR-100 (Gauss), where each class fills only a small part of a batch, the averages are close: $0.34$, $0.33$, and $0.30$.

\end{document}